\documentclass[11pt,a4paper]{article}

\usepackage[margin=1in]{geometry}
\usepackage{graphicx}
\usepackage{multirow}
\usepackage{amsmath,amssymb,amsfonts}
\usepackage{amsthm}
\usepackage{booktabs}
\usepackage{hyperref}

\begin{document}

\title{Model-Free Validation of Machine Learning Surrogate Models Using Regional Sensitivity Analysis}
\author{Dmitriy Kolyukhin\thanks{Independent Researcher, Luxembourg. ORCID: 0000-0003-2083-3731. Email: \texttt{d\_kolyukhin@protonmail.com}}}
\date{}

\maketitle

\begin{abstract}
Machine learning surrogate models are commonly evaluated by their predictive accuracy on hold-out data or through cross-validation, using metrics such as $R^2$, RMSE, and MAE. However, these metrics do not show whether a surrogate reproduces the input-output relationships of the reference model. Sensitivity analysis could answer this question, but most global sensitivity methods need to evaluate the model itself at specially designed input samples, which is impossible when the reference exists only as a fixed set of input-output pairs. This study proposes a model-free validation approach: the sensitivity structure of the reference and of the surrogate is estimated from the same given input-output sample, without access to the internals of either model, without a special sampling design, and without fitting any additional explanatory model. As the sensitivity analysis method we use Regional Sensitivity Analysis (RSA), which works directly on input-output samples; the same idea applies to other sample-based methods, such as PAWN. As one possible realization, we compare the complete pairwise Kolmogorov--Smirnov (KS) distance matrices obtained from the reference and from its machine learning surrogate, using four measures: Pearson and Spearman correlation coefficients, RMSE, and MAE. Comparison with other variants of the approach is left for future work.
	
The proposed approach is evaluated using three benchmark functions commonly used in global sensitivity analysis: the Ishigami function, the Sobol' $G$-function, and the Morris function. The benchmark experiments compare four modeling approaches: linear regression, polynomial regression, Random Forest, and extreme gradient boosting (XGBoost). A second set of targeted structural-diagnostic experiments examines selected model configurations. For the Ishigami function, we compare a Random Forest model with two Support Vector Regression (SVR) configurations. For the Sobol' $G$ and Morris functions, we compare a Random Forest model with two XGBoost configurations. In a controlled example, surrogates with similar predictive accuracy differ clearly in how well they reproduce the regional sensitivity structure of the reference, and a spurious dependence on an irrelevant input is detected; in the benchmarks, prediction metrics and RSA similarity are mostly consistent. A sample-based sensitivity comparison thus gives a model-free check that complements conventional prediction metrics.
\end{abstract}

\noindent\textbf{Keywords:} model-free validation, surrogate model validation, Regional Sensitivity Analysis, Kolmogorov--Smirnov distance, machine learning

\section{Introduction}\label{sec1}

Machine learning (ML) surrogate models are widely used to approximate computationally expensive mathematical models in engineering, environmental sciences, and physics \cite{forrester2008,marrel2024,sacks1989}. They are commonly evaluated using hold-out data or cross-validation, with predictive performance measured by metrics such as the coefficient of determination ($R^2$), root mean squared error (RMSE), and mean absolute error (MAE). However, these metrics show how accurately a model predicts the output, but not whether it preserves the input-output relationships of the original mathematical model. As a result, two surrogate models with similar prediction errors may capture these relationships differently. This distinction matters when a surrogate is expected not only to predict accurately but also to reproduce the behavior of the original system.

Several methods are used to interpret machine learning models and examine the role of their input variables. SHAP \cite{lundberg2017} and LIME \cite{ribeiro2016} explain individual predictions by estimating the contributions of input features. Partial Dependence Plots (PDP) \cite{friedman2001} and Accumulated Local Effects (ALE) \cite{apley2020}, in turn, show how model predictions change with selected input variables. These methods help explain model behavior, but do not directly assess whether a surrogate model preserves the input-output relationships of the reference model.

Global Sensitivity Analysis (GSA) provides a broader way to study
how input variables affect model outputs. It quantifies how
uncertainty in the inputs contributes to variation in the output
\cite{saltelli2008}. Several types of GSA methods have been
developed, including variance-based methods, such as Sobol'
indices \cite{sobol2001}; the Morris screening method
\cite{Morris1991}; derivative-based measures
\cite{kucherenko2009}; moment-independent methods
\cite{borgonovo2007}; and distribution-based approaches
\cite{borgonovo2016}. Recent reviews have discussed the use
of advanced machine learning methods in uncertainty
quantification and sensitivity analysis
\cite{tarantola2024,tian2024}.

Although GSA is increasingly used to study machine learning models, its applications mainly focus on input importance, uncertainty quantification, and model interpretation. Its use as a validation tool for surrogate models has received less attention. In particular, comparing the sensitivity structure of a surrogate model with that of its reference model is not a routine part of surrogate validation.

A practical obstacle limits the use of GSA for validating surrogates. Variance-based and derivative-based methods require evaluating the model at specially designed input samples (for example, the sampling schemes used to estimate Sobol' indices), and therefore need access to the model and a large number of new model runs. In many applications the reference is available only as a fixed set of input-output pairs, for example from an expensive simulation that was run once, or from measurements. In this situation such methods cannot be applied to the reference, and surrogates are validated by prediction metrics alone.

The main idea of this study is a \emph{model-free} validation of surrogate models by sensitivity analysis. We use sensitivity analysis methods that can be computed directly from a given input-output sample. The same sample of inputs is used for both models: the sensitivity structure of the reference is estimated from its responses, and that of the surrogate from its predictions at the same inputs. The two structures are then compared. This requires no access to the internals of either model, no additional model runs, no special sampling design, and no additional explanatory model, so it can be applied to surrogates of any type. Methods suitable for this purpose include Regional Sensitivity Analysis (RSA) \cite{hornberger1981,pianosi2016} and PAWN \cite{pianosi2015pawn}.
Estimators of some other sensitivity measures from a given sample also exist \cite{plischke2013} and could in principle serve as descriptors in the same framework.

In this study we use RSA. Instead of analyzing output variance, RSA investigates how the empirical probability distribution of an input variable changes across different regions of the response domain. In many RSA applications, pairwise KS distances between these distributions are aggregated into a scalar sensitivity index for each input variable, such as the maximum vertical distance (MVD), to support input ranking \cite{pianosi2015,Noaccoa2019}. PAWN \cite{pianosi2015pawn} is a related KS-based approach that summarizes the KS distances between conditional and unconditional output distributions in a scalar index. Our aim is different: we compare the sensitivity structure of a reference and its surrogate rather than rank inputs. As one possible realization of the model-free approach, we keep the pairwise KS distances in a complete RSA matrix and compare the matrices of the reference and the surrogate. This is a choice of one variant, not a claim that it is the only or the best one: other sample-based variants (scalar RSA indices, PAWN) fit the same approach, and their comparison is left for future work.

The proposed approach is evaluated using three benchmark
functions commonly used in global sensitivity analysis:
the Ishigami function, the Sobol' $G$-function, and the
Morris function. The first set of experiments compares
four modeling approaches: linear regression, polynomial
regression, Random Forest, and extreme gradient boosting
(XGBoost) \cite{breiman2001,chen2016,hastie2009}.
A second set of targeted structural-diagnostic experiments
uses selected model configurations to further examine
the relationship between predictive accuracy and RSA
similarity.

The main contributions of this work are as follows:

\begin{itemize}
	\item We propose a model-free approach to validating surrogate models: the sensitivity structure of the reference and of the surrogate is estimated by sample-based sensitivity analysis from the same given input-output sample, and the two are compared. The approach needs neither access to the models nor additional model runs nor a special sampling design, and complements prediction metrics.

	\item We implement this approach with Regional Sensitivity Analysis, comparing the complete pairwise Kolmogorov--Smirnov (KS) distance matrices of the reference and of the surrogate, and test it on a controlled example and three benchmark functions. Other sample-based variants (for example scalar RSA indices or PAWN) are not compared here and are left for future work.
\end{itemize}

\section{Methodology}

\subsection{Regional Sensitivity Analysis}

Consider a mathematical model

\begin{equation}
Y=f(\mathbf{X}),
\end{equation}
where $\mathbf{X}=(X_1,X_2,\ldots,X_M)$ is a vector of uncertain input variables and $Y$ is the model response.

Regional Sensitivity Analysis (RSA) examines how the distribution of each input variable changes across different regions of the model response. Unlike variance-based methods, RSA does not decompose the output variance into contributions from individual input variables. Instead, it compares the conditional distributions of input variables for different groups of model responses.

Following the RSA procedure implemented in the SAFE Toolbox \cite{pianosi2015,Noaccoa2019}, the model responses are divided into $G$ approximately equiprobable groups, denoted by $\Omega_1,\Omega_2,\ldots,\Omega_G$. Here, each $\Omega_g$ represents the set of sample indices assigned to response group $g$.

For each group, the empirical cumulative distribution function (ECDF) of every input variable is calculated. For the $i$-th input variable and the $g$-th response group, it is defined as

\begin{equation}
F_{i,g}(x)=
\frac{1}{N_g}
\sum_{k \in \Omega_g}
I(X_i^{(k)} \le x),
\end{equation}
where $N_g$ is the number of samples in group $\Omega_g$ and $I(\cdot)$ is the indicator function.

The differences between the conditional distributions are quantified using the two-sample Kolmogorov--Smirnov (KS) statistic. For each pair of response groups $(g,h)$, the statistic is defined as

\begin{equation}
D_{i,g,h}
=
\sup_x
\left|
F_{i,g}(x)-F_{i,h}(x)
\right|.
\end{equation}

The KS statistic represents the maximum vertical distance between two empirical cumulative distribution functions. Its values range from 0, indicating identical empirical distributions, to 1, corresponding to the maximum possible difference.

%%%%%%%%%%%%%%%%%%%%%%%%%%%%%%%%%%%%%%%%%%%%%%%%%%%%%

\subsection{Construction of the Pairwise KS-Distance Matrix}

For each input variable, the KS statistic is computed for every
pair of response groups.

If the response is divided into $G$ groups, the number of unique
group pairs is

\begin{equation}
P=\frac{G(G-1)}{2}.
\end{equation}

Let $(g_p,h_p)$, $p=1,\ldots,P$, denote the unique pairs of response
groups, listed in a fixed order, with $g_p<h_p$. For the $i$-th
input variable, the corresponding KS distance is denoted by

\begin{equation}
D_{i,p}=D_{i,g_p,h_p}.
\end{equation}

The $P$ pairwise KS distances for each input variable are collected
into a column vector

\begin{equation}
\mathbf{d}_i=
\begin{bmatrix}
D_{i,1}\\
D_{i,2}\\
\vdots\\
D_{i,P}
\end{bmatrix}.
\end{equation}

Arranging these vectors as columns gives the complete RSA matrix

\begin{equation}
\mathbf{K}
=
\begin{bmatrix}
D_{1,1} & D_{2,1} & \cdots & D_{M,1}\\
D_{1,2} & D_{2,2} & \cdots & D_{M,2}\\
\vdots & \vdots & \ddots & \vdots\\
D_{1,P} & D_{2,P} & \cdots & D_{M,P}
\end{bmatrix}
\in [0,1]^{P\times M},
\end{equation}
where rows correspond to pairs of response groups and columns
correspond to input variables.

In comparisons between a reference model and a surrogate model,
both are evaluated using the same input sample set $\mathbf{X}$.
However, their response vectors are partitioned independently
into $G=10$ approximately equiprobable quantile groups, with
adjustments when repeated response values occur.

The ordering of response-group pairs is kept identical in both
RSA matrices. Thus, corresponding rows represent the same pairs
of response-quantile ranks, although the absolute response
intervals defining the groups may differ between the two models.

Throughout the experiments, we use $G=10$, resulting in
$P=45$ unique pairs of response groups for each input variable.

%%%%%%%%%%%%%%%%%%%%%%%%%%%%%%%%%%%%%%%%%%%%%%%%%%%%%

\subsection{Model-Free Comparison Framework}

The framework uses only a sample of inputs $\mathbf{X}$, the
corresponding responses $\mathbf{Y}$ of the reference model, and
the predictions $\hat{\mathbf{Y}}$ of the surrogate at the same
inputs. Neither model is evaluated at any other points, no special
sampling design is needed, and no additional model is fitted. Any
sensitivity analysis method that can be computed from an
input-output sample can serve as a sensitivity descriptor
$S(\cdot,\cdot)$. The descriptors of the reference,
$S^{(r)}=S(\mathbf{X},\mathbf{Y})$, and of the surrogate,
$S^{(s)}=S(\mathbf{X},\hat{\mathbf{Y}})$, are then compared, and
the agreement between them shows how well the surrogate preserves
the input-output relationships of the reference model.

In this study the descriptor is the complete RSA matrix, and the
two descriptors are compared as follows. Let $\mathbf{K}^{(r)}$
denote the RSA matrix of the reference model and
$\mathbf{K}^{(s)}$ the corresponding matrix of the surrogate model.
Their comparison is defined as

\begin{equation}
C =
f\!\left(
\operatorname{vec}\!\left(\mathbf{K}^{(r)}\right),
\operatorname{vec}\!\left(\mathbf{K}^{(s)}\right)
\right),
\end{equation}
where $\operatorname{vec}(\cdot)$ denotes vectorization of the
RSA matrix, and $f(\cdot,\cdot)$ represents a matrix comparison
measure. The selected measures are described in the following
subsection.

In this study, structural similarity refers to the degree of
agreement between the pairwise RSA matrices of the reference
and surrogate models. Other descriptors that fit the same framework,
such as scalar RSA indices or PAWN indices, are not examined here
(see Section~\ref{sec13}).

%%%%%%%%%%%%%%%%%%%%%%%%%%%%%%%%%%%%%%%%%%%%%%%%%%%%%

\subsection{Matrix Comparison Measures}

For each experiment, the RSA matrix of the reference model was compared with the corresponding matrix of each surrogate model. Both matrices were vectorized before comparison.

Let $\mathbf{k}^{(r)}$ and $\mathbf{k}^{(s)}$ denote the vectorized RSA matrices of the reference and surrogate models, respectively. Four matrix-comparison measures were used:

\begin{itemize}
	\item \textit{Pearson correlation coefficient}, which measures the linear association between corresponding elements of the two matrices.
	
	\item \textit{Spearman correlation coefficient}, which measures the rank correlation between the matrix elements.
	
	\item \textit{Root Mean Squared Error (RMSE)}, which measures the average magnitude of the differences between corresponding matrix elements:
	\begin{equation}
	\mathrm{RMSE}
	=
	\sqrt{
		\frac{1}{L}
		\sum_{\ell=1}^{L}
		(k_{\ell}^{(r)}-k_{\ell}^{(s)})^2
	},
	\end{equation}
	
	\item \textit{Mean Absolute Error (MAE)}, which measures the average absolute difference between corresponding matrix elements:
	\begin{equation}
	\mathrm{MAE}
	=
	\frac{1}{L}
	\sum_{\ell=1}^{L}
	|k_{\ell}^{(r)}-k_{\ell}^{(s)}|,
	\end{equation}
\end{itemize}

where $L=PM$ is the total number of elements in each vectorized RSA matrix.

Pearson and Spearman correlation coefficients closer to 1 indicate stronger positive association between the two matrices. Lower RMSE and MAE values indicate smaller differences between their corresponding elements. These measures provide complementary information about the agreement between the reference and surrogate RSA matrices.

%%%%%%%%%%%%%%%%%%%%%%%%%%%%%%%%%%%%%%%%%%%%%%%%%%%%%

\section{Illustrative Example Comparing Prediction Accuracy and RSA Similarity}

RSA can be calculated directly from input-output samples without
fitting an additional explanatory model. This makes it possible
to compare the regional sensitivity patterns of a reference model
and its surrogate using the same input samples, regardless of the
surrogate's internal architecture. In this section, an illustrative example shows how RSA matrix comparison can reveal whether a surrogate departs from the reference, in addition to what conventional prediction performance metrics, such as $R^2$ and prediction RMSE, show.

\paragraph{Example with spurious sensitivity.}

This experiment introduces a
known structural error into one of the surrogate models.
This makes it possible to examine whether RSA can detect
an artificial input-output relationship that is absent
from the reference model.

The reference model is defined as

\begin{equation}
\label{eq:reference_model}
Y_{\mathrm{true}}
=
X_1^3+0.1X_2+\varepsilon ,
\end{equation}
where $\varepsilon$ is a normally distributed random noise
term with a standard deviation of 0.1. The input variables
$X_1$, $X_2$, and $X_3$ were sampled independently from a
uniform distribution over $[-2,2]$. A total of $N=10^4$ samples was generated using a pseudorandom number generator with seed 42.
Note that $X_3$ does not affect the reference model or the first surrogate model.

The first surrogate
model retains the functional structure of the reference
model, with small changes in the coefficients:

\begin{equation}
Y_{\mathrm{good}}
=
0.90X_1^3+0.11X_2 .
\end{equation}

The second surrogate model has a similar predictive accuracy
but includes an additional dependence on $X_3$:

\begin{equation}
Y_{\mathrm{bad}}
=
0.95X_1^3+0.1X_2+0.25X_3 .
\end{equation}

Since $X_3$ does not influence the reference model, its
contribution to $Y_{\mathrm{bad}}$ represents an artificial
sensitivity. Thus, although both surrogate models approximate
the reference output with similar accuracy, only the first
preserves its regional marginal sensitivity structure.

The comparison results are presented in
Table~\ref{tab:controlled_rsa_example}. We also include the noise-free reference function, $Y_{\mathrm{ideal}}=X_1^3+0.1X_2$, as an additional reference case. Since $Y_{\mathrm{true}}$ contains noise $\varepsilon$, even the noise-free function does not reproduce its RSA matrix exactly; the corresponding RSA RMSE (0.058) therefore serves as a noise floor for this comparison.

\begin{table}[ht]
	\centering
	\caption{Noise-free reference function (Ideal) and two surrogate models (Good and Bad) with similar prediction accuracy but different regional sensitivity structures.}
	\label{tab:controlled_rsa_example}
	\begin{tabular}{lccccc}
		\toprule
		Model & $R^2$ ($Y$) & RMSE ($Y$) & RMSE (RSA)
		& Pearson (RSA) & Spearman (RSA) \\
		\midrule
		Ideal & 0.999 & 0.101 & 0.058 & 0.992 & 0.950 \\
		Good  & 0.989 & 0.319 & 0.061 & 0.991 & 0.952 \\
		Bad   & 0.987 & 0.341 & 0.170 & 0.911 & 0.542 \\
		\bottomrule
	\end{tabular}
\end{table}

The two surrogate models have nearly identical predictive
performance. Their $R^2$ values differ by only 0.002,
and their prediction RMSE values are 0.319 and 0.341,
respectively. However, the RSA comparison reveals a clear
difference between them. The RSA RMSE of the good surrogate (0.061) is practically indistinguishable from the noise floor (0.058), whereas that of the model containing the artificial contribution of $X_3$ is 0.170, approximately 2.8 times higher than that of the good surrogate.

The correlation coefficients also show a difference.
Pearson correlation decreases from 0.991 to 0.911, while
Spearman correlation drops from 0.952 to 0.542. The latter
indicates a substantial change in the relative ordering of
the pairwise KS distances in the two RSA matrices.

This experiment shows that a surrogate model can achieve
high predictive accuracy while introducing sensitivities
that are absent from the reference model. RSA matrix comparison detects this difference and provides information about the preservation of regional input-output relationships.

\section{Experimental Setup}

\subsection{Experimental Design}
\label{sec:experimental_design}

The experiments were organized into two complementary
series.

The first series, referred to as the
\textit{Four-Model Benchmark Evaluation}, compares four
predictive modeling approaches: Linear Regression,
Polynomial Regression, Random Forest (RF), and XGBoost.
All four models are evaluated using the three benchmark
functions described below.

The second series, referred to as the
\textit{Targeted Structural-Diagnostic Experiments},
examines selected model configurations to investigate
differences between predictive accuracy and RSA similarity.
For the Ishigami function, an RF model is compared with
two Support Vector Regression (SVR) configurations that
differ in the kernel parameter $\gamma$. For the Sobol'
$G$ and Morris functions, an RF model is compared with
two XGBoost configurations: a shallow model and a
high-capacity model.

The following subsections describe the benchmark functions,
data generation procedure, predictive models, and
hyperparameter settings used in both series.

\subsection{Benchmark Functions}

We evaluate the proposed framework using three benchmark functions commonly used in global sensitivity analysis.

\subsubsection{Ishigami function}

The first benchmark is the \textit{Ishigami function}, defined as

\begin{equation}
Y=\sin(X_1)+7\sin^2(X_2)+0.1X_3^4\sin(X_1),
\end{equation}
where the input variables are independent and uniformly distributed:

\[
X_i\sim U(-\pi,\pi), \qquad i=1,2,3.
\]

The Ishigami function is highly nonlinear and includes an
interaction between $X_1$ and $X_3$. Its sensitivity indices
are known analytically, making it a useful benchmark for
evaluating sensitivity analysis methods. Separate training
and test datasets, each containing 5000 samples, were
generated independently.

\subsubsection{Sobol' function}

The second benchmark is the \textit{Sobol' $G$-function},
defined as

\begin{equation}
Y=
\prod_{i=1}^{M}
\frac{|4X_i-2|+a_i}{1+a_i},
\end{equation}
where
\[
X_i\sim U(0,1).
\]

The coefficients $a_i$ control the relative importance
of the corresponding input variables. By changing these
coefficients, the relative contribution of each input
to the model output can be adjusted, making the function
useful for evaluating GSA methods.

In this study, we use eight input variables and set the
coefficient vector to
$\mathbf{a}=(0,1,4.5,9,99,99,99,99)$.
Two independent datasets of 5000 samples each were
generated, one for training and one for testing.

\subsubsection{Morris function}

The third benchmark is the \textit{Morris function}, used
in global sensitivity analysis to study models with
multiple input variables and interactions of different
orders \cite{Morris1991,saltelli2008}.

The function is defined for 20 independent input variables:
\[
X_i \sim U(0,1), \qquad i=1,\ldots,20.
\]

The input variables are transformed as follows:
\[
w_i=
\begin{cases}
2(X_i-0.5), & i\neq 3,5,7,\\[1ex]
2\left(\dfrac{1.1X_i}{X_i+0.1}-0.5\right),
& i=3,5,7.
\end{cases}
\]

Thus, $X_3$, $X_5$, and $X_7$ undergo nonlinear
transformations, while the remaining variables are
linearly rescaled to the interval $[-1,1]$.

The model response is defined as

\begin{equation}
\begin{aligned}
Y ={}& b_0 + \sum_i b_i w_i \\
&+ \sum_{i<j} b_{ij} w_i w_j \\
&+ \sum_{i<j<k} b_{ijk} w_i w_j w_k \\
&+ \sum_{i<j<k<l} b_{ijkl} w_i w_j w_k w_l.
\end{aligned}
\end{equation}

All indices in the sums range from 1 to 20, with strictly
increasing indices within each interaction term.

The coefficients were selected to produce a combination
of first-order effects and interactions of up to fourth
order. Specifically, the constant term $b_0$ was sampled
from a standard normal distribution. For the linear terms,
the coefficients were set to $20.0$ for the first ten
variables, while the remaining coefficients were sampled
independently from a standard normal distribution.

For the two-way interactions, the coefficients were set
to $-15.0$ for all pairs satisfying
$1\leq i<j\leq 6$. The remaining two-way interaction
coefficients were sampled independently from a standard
normal distribution. For the three-way interactions,
the coefficients were set to $-10.0$ for all triples
satisfying $1\leq i<j<k\leq 5$, while all other
three-way interaction coefficients were set to zero.
Similarly, the four-way interaction coefficients were
set to $5.0$ for all quadruples satisfying
$1\leq i<j<k<l\leq 4$, with all other coefficients
set to zero.

All randomly sampled coefficients were generated once
and kept fixed when constructing the training and test
datasets. Two independent datasets, each containing
5000 samples, were generated using the same underlying
function.

%%%%%%%%%%%%%%%%%%%%%%%%%%%%%%%%%%%%%%%%%%%%%%%%%%%%%%%%%%%

\subsection{Data Generation}

For each benchmark function, input samples were generated
using Monte Carlo sampling from the prescribed probability
distributions. The corresponding model outputs were calculated
by evaluating the analytical benchmark functions at each
input sample. This resulted in datasets consisting of input
variables ($\mathbf{X}$) and their corresponding model
responses ($\mathbf{Y}$).

For RSA comparison, surrogate predictions were evaluated
at the same input samples used to calculate the reference
outputs. This ensured that the RSA matrices of the reference
and surrogate models were based on identical input samples.

%%%%%%%%%%%%%%%%%%%%%%%%%%%%%%%%%%%%%%%%%%%%%%%%%%%%%%%%%%%

\subsection{Predictive Models}

Four types of predictive models were used in the benchmark experiments: Linear Regression, Polynomial Regression, Random Forest (RF), and extreme gradient boosting (XGBoost). Linear Regression and Polynomial Regression serve as parametric baselines, while RF and XGBoost are tree-based ensemble methods that can capture nonlinear relationships.

Support Vector Regression (SVR) was also used in the
targeted experiments for the Ishigami function. An RF
baseline model was compared with two SVR configurations
that differed only in the kernel parameter $\gamma$.
For the Sobol' $G$ and Morris functions, the RF baseline
was compared with two XGBoost configurations that
differed in model capacity. These experiments allow
us to examine how changes in model configuration
affect predictive accuracy and RSA similarity.

For each benchmark function, models were trained using the same training samples and corresponding analytical model outputs. Predictions were then obtained for both training and test samples. These predictions were used to construct the surrogate RSA matrices, which were compared with the corresponding matrices of the analytical reference models.

\subsection{Hyperparameter Settings and Implementation Details}
\label{sec:hyperparameters}

The main hyperparameter settings are summarized below.
Full configurations for the Four-Model Benchmark Evaluation
are available in the code repository. The settings specific
to the Targeted Structural-Diagnostic Experiments are
described in detail here.

\begin{itemize}
	
	\item \textbf{Polynomial Regression:}
	Degree-2 polynomial features (\texttt{degree=2}),
	including interaction terms, were used. The regression
	coefficients were estimated using ordinary least squares.
	
	\item \textbf{Random Forest (RF):}
	The Four-Model Benchmark Evaluation used
	\texttt{n\_estimators=500}. In the Targeted
	Structural-Diagnostic Experiments, the RF baseline
	configuration used \texttt{n\_estimators=300},
	\texttt{max\_depth=None}, and
	\texttt{random\_state=42}.
	
	\item \textbf{XGBoost:}
	The Four-Model Benchmark Evaluation used
	\texttt{n\_estimators=500}. In the Targeted
	Structural-Diagnostic Experiments for the Sobol'
	$G$-function and Morris function, two configurations
	were considered:
	
	\begin{itemize}
		\item \textbf{XGB (Shallow):}
		\texttt{n\_estimators=150},
		\texttt{max\_depth=3},
		\texttt{learning\_rate=0.1}, and
		\texttt{random\_state=42}.
		
		\item \textbf{XGB (High-capacity):}
		\texttt{n\_estimators=600},
		\texttt{max\_depth=8},
		\texttt{learning\_rate=0.03},
		\texttt{subsample=0.9},
		\texttt{colsample\_bytree=0.9}, and
		\texttt{random\_state=42}.
	\end{itemize}
	
	\item \textbf{Support Vector Regression (SVR):}
	In the Ishigami experiments, both configurations used
	an RBF kernel with \texttt{C=10.0} and
	\texttt{epsilon=0.01}. They differed only in the kernel
	parameter $\gamma$: the default configuration used
	\texttt{gamma='scale'}, while the tuned configuration
	used \texttt{gamma=0.5}.
	
\end{itemize}

\noindent\textbf{Scaling, Model Selection, and Test Evaluation.}

Whenever feature scaling was applied, the scaler was fitted
on the training data and then used to transform the test
data. This prevented information from the test set from
entering the preprocessing stage.

The configurations used in the Targeted
Structural-Diagnostic Experiments were deliberately selected
to compare different model settings. These included
different SVR kernel parameters and XGBoost models with
different depths and capacities. No automated RSA-based
hyperparameter optimization was performed.

All reported test results were obtained using an independent
test set of $N=5000$ samples, which was not used for model
selection.

%%%%%%%%%%%%%%%%%%%%%%%%%%%%%%%%%%%%%%%%%%%%%%%%%%%%%%%%%%%

\section{Results}

The results are presented in two parts. The first part compares
four predictive modeling approaches across three benchmark
functions. The second part presents targeted structural-diagnostic
experiments using selected model configurations to examine
differences between predictive accuracy and RSA similarity.

For each experiment, results are reported separately for the
training and test datasets. Predictive performance is assessed
using $R^2$, while RSA similarity is evaluated using the
matrix-comparison measures described in the previous section.

%%%%%%%%%%%%%%%%%%%%%%%%%%%%%%%%%%%%%%%%%%%%%%%%%%%%%%%%%%%

\subsection{Four-Model Benchmark Evaluation}
\label{sec:four_model_benchmark}

\subsubsection{Ishigami Function}
\label{sec:ishigami_results_0}

The Ishigami function is highly nonlinear and includes
interaction effects between input variables. It provides
a useful test of how well different surrogate models
reproduce both the model output and its regional
sensitivity structure.

Tables~\ref{tab:ishigami_results_train_0} and
\ref{tab:ishigami_results_test_0} present the results
for the training and test datasets, respectively.

\begin{table}[ht]
	\centering
	\caption{Comparison of surrogate models for the Ishigami function on the training dataset.}\label{tab:ishigami_results_train_0}%
	\begin{tabular}{lccccc}
		\toprule
		Model & $R^2$ ($Y$) & Spearman (RSA) & Pearson (RSA) & RMSE (RSA) & MAE (RSA) \\
		\midrule
		Linear Regression     & 0.199 & 0.437 & 0.553 & 0.384 & 0.2616 \\
		Polynomial Regression & 0.227 & 0.437 & 0.634 & 0.295 & 0.202  \\
		Random Forest         & 0.996 & 0.985 & 0.998 & 0.014 & 0.011  \\
		XGBoost               & 0.999 & 0.988 & 0.998 & 0.012 & 0.010  \\
		\bottomrule
	\end{tabular}
\end{table}

\begin{table}[ht]
	\centering
	\caption{Comparison of surrogate models for the Ishigami function on the test dataset.}
	\label{tab:ishigami_results_test_0}%
	\begin{tabular}{lccccc}
		\toprule
		Model & $R^2$ ($Y$) & Spearman (RSA) & Pearson (RSA) & RMSE (RSA) & MAE (RSA) \\
		\midrule
		Linear Regression     & 0.180 & 0.482 & 0.545 & 0.388 & 0.264 \\
		Polynomial Regression & 0.198 & 0.458 & 0.632 & 0.295 & 0.201 \\
		Random Forest         & 0.971 & 0.971 & 0.994 & 0.024 & 0.018 \\
		XGBoost               & 0.994 & 0.980 & 0.996 & 0.018 & 0.015 \\
		\bottomrule
	\end{tabular}
\end{table}

The results show a consistent pattern across the two
datasets. Linear Regression and Polynomial Regression
have relatively low predictive accuracy and weaker RSA
similarity. On the test dataset, their $R^2$ values are
0.180 and 0.198, respectively, while their RSA
Spearman correlations are 0.482 and 0.458.

Random Forest and XGBoost perform considerably better.
Their test $R^2$ values reach 0.971 and 0.994, while
their RSA Spearman correlations are 0.971 and 0.980.
The corresponding RSA RMSE values are also low
(0.024 and 0.018).

In this example, predictive accuracy and RSA similarity
provide a broadly consistent assessment of model
performance. However, these results alone do not show
whether RSA can distinguish between models with similar
predictive accuracy. This question is addressed in the
targeted structural-diagnostic experiments.

%%%%%%%%%%%%%%%%%%%%%%%%%%%%%%%%%%%%%%%%%%%%%%%%%%%%%%%%%%%
\subsubsection{Sobol' function}
\label{sec:sobol_results_0}

The Sobol' $G$-function provides a benchmark with a
multiplicative structure and different levels of input
importance. Tables~\ref{tab:sobol_results_train_0}
and~\ref{tab:sobol_results_test_0} show the results
for the training and test datasets, respectively.

\begin{table}[ht]
	\centering
	\caption{Comparison of surrogate models for the Sobol' $G$ function on the training dataset.}
	\label{tab:sobol_results_train_0}%
	\begin{tabular}{lccccc}
		\toprule
		Model & $R^2$ ($Y$) & Spearman (RSA) & Pearson (RSA) & RMSE (RSA) & MAE (RSA) \\
		\midrule
		Linear Regression     & 0.0   & 0.253 & 0.482 & 0.178 & 0.112 \\
		Polynomial Regression & 0.869 & 0.482 & 0.837 & 0.067 & 0.041 \\
		Random Forest         & 0.996 & 0.824 & 0.994 & 0.013 & 0.011 \\
		XGBoost               & 0.999 & 0.895 & 0.996 & 0.010 & 0.008 \\
		\bottomrule
	\end{tabular}
\end{table}

\begin{table}[ht]
	\centering
	\caption{Comparison of surrogate models for the Sobol' $G$ function on the test dataset.}
	\label{tab:sobol_results_test_0}%
	\begin{tabular}{lccccc}
		\toprule
		Model & $R^2$ ($Y$) & Spearman (RSA) & Pearson (RSA) & RMSE (RSA) & MAE (RSA) \\
		\midrule
		Linear Regression      & 0.0   & 0.320 & 0.511 & 0.169 & 0.105 \\
		Polynomial Regression  & 0.860 & 0.487 & 0.827 & 0.070 & 0.042 \\
		Random Forest          & 0.974 & 0.675 & 0.984 & 0.023 & 0.018 \\
		XGBoost                & 0.993 & 0.798 & 0.991 & 0.017 & 0.013 \\
		\bottomrule
	\end{tabular}
\end{table}

XGBoost achieves the best results on both datasets.
On the test set, it reaches an $R^2$ of 0.993,
compared with 0.974 for Random Forest. Its RSA
Spearman correlation is also higher (0.798 versus
0.675), while the RSA RMSE is lower (0.017 versus
0.023).

The two correlation measures give different pictures of the agreement between the RSA matrices. For both Random Forest and XGBoost, Pearson correlations remain high (0.984 and 0.991), whereas the corresponding Spearman values are noticeably lower (0.675 and 0.798). A possible explanation is that the KS distances for inputs with negligible influence (here, the four inputs with $a_i=99$) are small and dominated by sampling noise, so that their relative ordering, which affects the Spearman coefficient but hardly affects the Pearson coefficient, is largely random.

Polynomial Regression shows moderate predictive
performance, with a test $R^2$ of 0.860, but its
RSA similarity is considerably lower than that of
the tree-based models. Linear Regression performs
poorly in both prediction and RSA comparison.

Overall, the results show that predictive accuracy
and RSA similarity provide broadly consistent model
rankings for this benchmark. The Spearman correlation over the whole matrix is lowered by the noise in the elements of the least influential inputs.

%%%%%%%%%%%%%%%%%%%%%%%%%%%%%%%%%%%%%%%%%%%%%%%%%%%%%%%%%%%

\subsubsection{Morris Function}
\label{sec:morris_results_0}

The Morris function provides a higher-dimensional benchmark
with 20 input variables and interaction terms up to the
fourth order. Tables~\ref{tab:morris_results_train_0}
and~\ref{tab:morris_results_test_0} show the results
for the training and test datasets, respectively.

\begin{table}[ht]
	\centering
	\caption{Comparison of surrogate models for the Morris function on the training dataset.}
	\label{tab:morris_results_train_0}%
	\begin{tabular}{lccccc}
		\toprule
		Model & $R^2$ ($Y$) & Spearman (RSA) & Pearson (RSA) & RMSE (RSA) & MAE (RSA) \\
		\midrule
		Linear Regression     & 0.466 & 0.690 & 0.924 & 0.053 & 0.033 \\
		Polynomial Regression & 0.934 & 0.754 & 0.959 & 0.025 & 0.019 \\
		Random Forest         & 0.936 & 0.761 & 0.961 & 0.029 & 0.021 \\
		XGBoost               & 0.988 & 0.836 & 0.979 & 0.019 & 0.015 \\
		\bottomrule
	\end{tabular}
\end{table}

\begin{table}[ht]
	\centering
	\caption{Comparison of surrogate models for the Morris function on the test dataset.}
	\label{tab:morris_results_test_0}%
	\begin{tabular}{lccccc}
		\toprule
		Model & $R^2$ ($Y$) & Spearman (RSA) & Pearson (RSA) & RMSE (RSA) & MAE (RSA) \\
		\midrule
		Linear Regression      & 0.463 & 0.655 & 0.908 & 0.056 & 0.034 \\
		Polynomial Regression  & 0.914 & 0.747 & 0.962 & 0.025 & 0.019 \\
		Random Forest          & 0.537 & 0.600 & 0.897 & 0.057 & 0.034 \\
		XGBoost                & 0.869 & 0.677 & 0.940 & 0.035 & 0.025 \\
		\bottomrule
	\end{tabular}
\end{table}

The training results show that XGBoost achieves the highest
predictive accuracy, with an $R^2$ of 0.988. It also obtains
the strongest RSA agreement, with a Spearman correlation
of 0.836 and an RSA RMSE of 0.019.

The test results present a different picture. Polynomial
Regression achieves the highest test $R^2$ (0.914) and
also provides the best RSA results, with a Spearman
correlation of 0.747 and an RSA RMSE of 0.025. In contrast,
the performance of Random Forest and XGBoost decreases
between the training and test datasets. For Random Forest,
$R^2$ drops from 0.936 to 0.537, while its RSA Spearman
correlation decreases from 0.761 to 0.600. XGBoost shows
a similar trend, with $R^2$ decreasing from 0.988 to
0.869 and RSA Spearman decreasing from 0.836 to 0.677.

On the test dataset, Random Forest has a higher $R^2$ than Linear Regression (0.537 versus 0.463), while its RSA Spearman correlation is slightly lower (0.600 versus 0.655). The RSA RMSE and MAE of the two models are practically the same (0.057 versus 0.056 and 0.034 versus 0.034). Since the differences in the RSA measures are small, we do not interpret them as evidence of a different ranking of the two models.

Overall, in this benchmark the assessments based on $R^2$ and on RSA similarity are broadly consistent. The differences between the training and test results indicate that the preservation of regional sensitivity patterns may deteriorate together with predictive performance.

%%%%%%%%%%%%%%%%%%%%%%%%%%%%%%%%%%%%%%%%%%%%%%%%%%%%%%%%%%%

\subsection{Targeted Structural-Diagnostic Experiments}

\subsubsection{Ishigami Function}
\label{sec:ishigami_results}

This experiment examines how different model configurations
affect predictive accuracy and RSA similarity. We compare
three configurations: a baseline Random Forest (RF) model,
an SVR model with the default kernel parameter $\gamma$,
and an SVR model with $\gamma=0.5$.

Both SVR configurations use an RBF kernel, with
$C=10.0$ and $\epsilon=0.01$. They differ only in the
choice of $\gamma$. Results for the training and test
datasets are presented in Tables~\ref{tab:svr_iso_accuracy_train}
and~\ref{tab:svr_iso_accuracy_test}, respectively.

\begin{table}[ht]
	\centering
	\caption{Comparison of three surrogate configurations on the training dataset.}\label{tab:svr_iso_accuracy_train}%
	\begin{tabular}{lccccc}
		\toprule
		Model & Train $R^2$ & Spearman (RSA) & Pearson (RSA) & RMSE (RSA) & MAE (RSA) \\
		\midrule
		RF (Baseline)           & 0.9957 & 0.9873 & 0.9978 & 0.0135 & 0.0108 \\
		SVR (Default $\gamma$)        & 0.9417 & 0.8012 & 0.9092 & 0.0832 & 0.0560 \\
		SVR (Tuned $\gamma=0.5$)& 0.9998 & 0.9982 & 0.9998 & 0.0041 & 0.0033 \\
		\bottomrule
	\end{tabular}
\end{table}

\begin{table}[ht]
	\centering
	\caption{Comparison of three surrogate configurations on the test dataset.}\label{tab:svr_iso_accuracy_test}%
	\begin{tabular}{lccccc}
		\toprule
		Model & Test $R^2$ & Spearman (RSA) & Pearson (RSA) & RMSE (RSA) & MAE (RSA) \\
		\midrule
		RF (Baseline)           & 0.9709 & 0.9731 & 0.9940 & 0.0244 & 0.0181 \\
		SVR (Default $\gamma$)        & 0.9392 & 0.8381 & 0.9162 & 0.0805 & 0.0580 \\
		SVR (Tuned $\gamma=0.5$)& 0.9998 & 0.9980 & 0.9998 & 0.0039 & 0.0029 \\
		\bottomrule
	\end{tabular}
\end{table}

The default SVR model achieves a reasonably high test
$R^2$ of 0.9392. However, its RSA results differ
noticeably from those of the RF baseline. The Spearman
correlation is 0.8381, compared with 0.9731 for RF,
while the RSA RMSE is 0.0805, more than three times
the RF value of 0.0244. Thus, although the default
SVR predicts the reference output reasonably well,
its regional sensitivity structure agrees less closely
with that of the reference model.

Changing the SVR kernel parameter to $\gamma=0.5$
improves both predictive accuracy and RSA similarity.
On the test dataset, $R^2$ increases to 0.9998,
the Spearman correlation reaches 0.9980, and the
RSA RMSE decreases to 0.0039. Similar results are
observed on the training dataset.

This example shows that the choice of model
configuration can affect both predictive accuracy
and the preservation of regional sensitivity
patterns. RSA matrix comparison provides an additional
way to assess these changes, beyond conventional
prediction metrics.

%%%%%%%%%%%%%%%%%%%%%%%%%%%%%%%%%%%%%%%%%%%%%%%%%%%%%%%%%%%

\subsubsection{Sobol' $G$-Function}
\label{sec:sobol_results}

This experiment examines the relationship between
predictive accuracy and RSA similarity for the Sobol'
$G$-function. Three model configurations are compared:
a baseline Random Forest (RF), a shallow XGBoost model,
and a high-capacity XGBoost model. The two XGBoost
configurations differ in model complexity and
hyperparameter settings, as described in
Section~\ref{sec:hyperparameters}.

The results for the training and test datasets are
presented in Tables~\ref{tab:sobol_results_train}
and~\ref{tab:sobol_results_test}, respectively.

\begin{table}[ht]
	\centering
	\caption{Comparison of the three model configurations on the Sobol' $G$-function (training dataset).}
	\label{tab:sobol_results_train}%
	\begin{tabular}{lccccc}
		\toprule
		Model & Train $R^2$ & Spearman (RSA) & Pearson (RSA) & RMSE (RSA) & MAE (RSA) \\
		\midrule
		RF (Baseline)     & 0.9963 & 0.8188 & 0.9940 & 0.0135 & 0.0106 \\
		XGB (Shallow)  & 0.9875 & 0.7064 & 0.9723 & 0.0289 & 0.0200 \\
		XGB (High-capacity)       & 0.9999 & 0.9629 & 0.9988 & 0.0060 & 0.0047 \\
		\bottomrule
	\end{tabular}
\end{table}

\begin{table}[ht]
	\centering
	\caption{Comparison of the three model configurations on the Sobol' $G$-function (test dataset).}
	\label{tab:sobol_results_test}%
	\begin{tabular}{lccccc}
		\toprule
		Model & Test $R^2$ & Spearman (RSA) & Pearson (RSA) & RMSE (RSA) & MAE (RSA) \\
		\midrule
		RF (Baseline)     & 0.9740 & 0.6730 & 0.9839 & 0.0232 & 0.0180 \\
		XGB (Shallow)  & 0.9820 & 0.6469 & 0.9631 & 0.0344 & 0.0232 \\
		XGB (High-capacity)       & 0.9872 & 0.7864 & 0.9897 & 0.0178 & 0.0139 \\
		\bottomrule
	\end{tabular}
\end{table}

The training results show that XGB (High-capacity)
achieves the best performance, with an $R^2$ of 0.9999,
a Spearman correlation of 0.9629, and an RSA RMSE
of 0.0060. RF (Baseline) also shows good agreement
with the reference model, while XGB (Shallow) has
lower values for all RSA measures.

On the test dataset, XGB (High-capacity) has the highest $R^2$ (0.9872) and also the best RSA results among the three configurations (Spearman correlation 0.7864, Pearson correlation 0.9897, RSA RMSE 0.0178). The ranking of the other two configurations differs between the criteria: XGB (Shallow) has a slightly higher $R^2$ than RF (Baseline) (0.9820 versus 0.9740), but all four RSA measures favor RF; for example, the RSA RMSE is 0.0232 for RF and 0.0344 for XGB (Shallow). The two XGBoost configurations have similar test $R^2$ (0.9820 and 0.9872), while their RSA RMSE differs by a factor of about 1.9 (0.0344 versus 0.0178), and their Spearman correlations are 0.6469 and 0.7864.

These results suggest that models with similar $R^2$ can differ in how well they reproduce the RSA matrix of the reference model, and that close models may be ranked differently by $R^2$ and by RSA similarity. The best configuration is the same under both criteria.

%%%%%%%%%%%%%%%%%%%%%%%%%%%%%%%%%%%%%%%%%%%%%%%%%%%%%%%%%%%

\subsubsection{Morris Function}
\label{sec:morris_results}

The Morris benchmark extends the diagnostic experiments
to a high-dimensional model with 20 input variables and
interaction terms up to the fourth order. We compare
three surrogate configurations: RF (Baseline),
XGB (Shallow), and XGB (High-capacity).

Tables~\ref{tab:morris_results_train} and
\ref{tab:morris_results_test} present the results
for the training and test datasets, respectively.

\begin{table}[ht]
	\centering
	\caption{Comparison of surrogate configurations for the Morris function on the training dataset.}
	\label{tab:morris_results_train}%
	\begin{tabular}{lccccc}
		\toprule
		Model & Train $R^2$ & Spearman (RSA) & Pearson (RSA) & RMSE (RSA) & MAE (RSA) \\
		\midrule
		RF (Baseline)     & 0.9365 & 0.7744 & 0.9629 & 0.0283 & 0.0204 \\
		XGB (Shallow)  & 0.7727 & 0.6691 & 0.9363 & 0.0420 & 0.0286 \\
		XGB (High-capacity)       & 0.9996 & 0.9480 & 0.9956 & 0.0081 & 0.0063 \\
		\bottomrule
	\end{tabular}
\end{table}

\begin{table}[ht]
	\centering
	\caption{Comparison of surrogate configurations for the Morris function on the test dataset.}
	\label{tab:morris_results_test}%
	\begin{tabular}{lccccc}
		\toprule
		Model & Test $R^2$ & Spearman (RSA) & Pearson (RSA) & RMSE (RSA) & MAE (RSA) \\
		\midrule
		RF (Baseline)     & 0.5363 & 0.5687 & 0.8912 & 0.0586 & 0.0359 \\
		XGB (Shallow)  & 0.6631 & 0.6384 & 0.9155 & 0.0484 & 0.0312 \\
		XGB (High-capacity)       & 0.7921 & 0.6713 & 0.9306 & 0.0402 & 0.0272 \\
		\bottomrule
	\end{tabular}
\end{table}

The training results show that XGB (High-capacity)
achieves the best performance, with an $R^2$ of 0.9996.
It also provides the highest RSA similarity, with a
Spearman correlation of 0.9480 and an RSA RMSE of 0.0081.
RF (Baseline) performs better than XGB (Shallow) on
both prediction and RSA measures.

The test results show a similar ranking of the three
configurations. XGB (High-capacity) achieves the highest
$R^2$ (0.7921), while also obtaining the best RSA results:
a Spearman correlation of 0.6713 and an RSA RMSE of
0.0402. XGB (Shallow) ranks second, followed by
RF (Baseline). Thus, for this benchmark, the ranking
based on predictive accuracy is consistent with the
ranking based on RSA similarity.

All three configurations show a decrease in performance
between the training and test datasets. This is reflected
not only in lower $R^2$ and Spearman values, but also
in higher RSA errors. The changes are particularly
noticeable for RF (Baseline) and XGB (High-capacity).
These results show that the preservation of regional
sensitivity patterns can also deteriorate when a model
is evaluated on independent data.

\section{Conclusion}\label{sec13}

This study proposed a model-free approach to validating machine
learning surrogate models by sensitivity analysis. The sensitivity
structure of the reference and of the surrogate is estimated from
the same given input-output sample and then compared. Unlike
methods that need to evaluate the model at specially designed
samples, the approach works when the reference is available only
as a set of input-output pairs. It requires no access to the
internal structure of either model, no additional model runs, and
no additional explanatory model, so it can be applied to surrogates
based on different learning algorithms and architectures. We
implemented the approach with Regional Sensitivity Analysis (RSA):
the complete pairwise Kolmogorov--Smirnov (KS) distance matrices of
the reference and of the surrogate were compared using Pearson and
Spearman correlation coefficients, RMSE, and MAE.

The framework was evaluated using three benchmark functions:
Ishigami, Sobol' $G$, and Morris. The Four-Model Benchmark
Evaluation compared Linear Regression, Polynomial Regression,
Random Forest, and XGBoost. Additional Targeted
Structural-Diagnostic Experiments examined selected
configurations of Random Forest, SVR, and XGBoost.

The results show that predictive accuracy and RSA similarity
do not always provide the same assessment of a surrogate
model. The controlled example demonstrated that models with similar prediction accuracy can differ substantially in their RSA matrices. In particular, the experiment with
spurious sensitivity showed that RSA can detect an artificial
dependence on an input variable that does not affect the
reference model. The benchmark experiments also revealed
cases in which models with similar or different predictive
accuracy exhibited different levels of RSA similarity.
Together, these results indicate that a sample-based RSA comparison can reveal how well surrogate models preserve the input-output relationships of their reference models, complementing prediction metrics, while in the benchmarks the two kinds of assessment are mostly consistent.

The proposed approach complements rather than replaces
conventional prediction metrics. While $R^2$ and RMSE
measure prediction accuracy, RSA provides additional
information about regional sensitivity structure.
Together, they give a broader view of surrogate model
performance.

This study has limitations. All experiments were performed on analytical benchmark functions with known sensitivity properties, in a single realization with a fixed random seed (42); repeated runs and confidence intervals were not computed, so small differences between models, such as those between Random Forest and Linear Regression on the Morris function, should not be interpreted. The effects of the sample size and of the number of response groups on the RSA comparison measures were also not examined; with about 500 points per response group in the benchmarks, the KS distances of inputs with little influence contain considerable sampling noise. Since RSA depends on the response only through its ranks, the comparison is invariant to monotone transformations of the surrogate output, and it characterizes the marginal regional sensitivity of each input at the given sample points only; it should therefore be used together with prediction metrics, not instead of them. Future work will address these issues and apply the approach to real-world models.

Finally, we used one variant of the approach: complete RSA matrices compared by four measures. The approach itself is not tied to this choice. Other sample-based descriptors, such as scalar RSA indices (MVD) or PAWN indices, can be used in the same framework, and the matrix variant can be compared with them. We did not do this here, because the aim of this study is to show that sensitivity-based validation is possible without access to the model, and a systematic comparison of variants is a separate task that we leave for future work.

\section*{Declarations}

\begin{itemize}
\item Code availability: The source code is available on GitHub at \url{https://github.com/multi-fractal/rsa-model-validation}.
\end{itemize}

\bibliographystyle{plain}
\bibliography{sn-bibliography}

@article{apley2020,
	author  = {Apley, D. W. and Zhu, J.},
	title   = {Visualizing the Effects of Predictor Variables in Black Box Supervised Learning Models},
	journal = {Journal of the Royal Statistical Society: Series B},
	volume  = {82},
	number  = {4},
	pages   = {1059--1086},
	year    = {2020}
}

@article{borgonovo2007,
	author  = {Borgonovo, E.},
	title   = {A New Uncertainty Importance Measure},
	journal = {Reliability Engineering \& System Safety},
	volume  = {92},
	number  = {6},
	pages   = {771--784},
	year    = {2007}
}

@article{borgonovo2016,
	author  = {Borgonovo, E. and Plischke, E.},
	title   = {Sensitivity Analysis: A Review of Recent Advances},
	journal = {European Journal of Operational Research},
	volume  = {248},
	number  = {3},
	pages   = {869--887},
	year    = {2016}
}

@article{breiman2001,
	author  = {Breiman, L.},
	title   = {Random Forests},
	journal = {Machine Learning},
	volume  = {45},
	number  = {1},
	pages   = {5--32},
	year    = {2001}
}

@inproceedings{chen2016,
	author    = {Chen, T. and Guestrin, C.},
	title     = {{XGBoost}: A Scalable Tree Boosting System},
	booktitle = {Proceedings of the 22nd ACM SIGKDD International Conference on Knowledge Discovery and Data Mining},
	pages     = {785--794},
	year      = {2016}
}

@book{forrester2008,
	author    = {Forrester, A. and Sobester, A. and Keane, A.},
	title     = {Engineering Design via Surrogate Modelling},
	publisher = {John Wiley \& Sons},
	address   = {Chichester, UK},
	year      = {2008}
}

@article{friedman2001,
	author  = {Friedman, J. H.},
	title   = {Greedy Function Approximation: A Gradient Boosting Machine},
	journal = {The Annals of Statistics},
	volume  = {29},
	number  = {5},
	pages   = {1189--1232},
	year    = {2001}
}

@book{hastie2009,
	author    = {Hastie, T. and Tibshirani, R. and Friedman, J.},
	title     = {The Elements of Statistical Learning},
	edition   = {2},
	publisher = {Springer},
	address   = {New York},
	year      = {2009}
}

@article{hornberger1981,
	author  = {Hornberger, G. M. and Spear, R. C.},
	title   = {An Approach to the Preliminary Analysis of Environmental Systems},
	journal = {Journal of Environmental Management},
	volume  = {12},
	number  = {1},
	pages   = {7--18},
	year    = {1981}
}

@article{kucherenko2009,
	author  = {Kucherenko, S. and Rodriguez-Fernandez, M.
	and Pantelides, C. and Shah, N.},
	title   = {Monte Carlo evaluation of derivative-based global sensitivity measures},
	journal = {Reliability Engineering \& System Safety},
	volume  = {94},
	number  = {7},
	pages   = {1135--1148},
	year    = {2009}
}

@inproceedings{lundberg2017,
	author    = {Lundberg, S. M. and Lee, S.-I.},
	title     = {A Unified Approach to Interpreting Model Predictions},
	booktitle = {Advances in Neural Information Processing Systems},
	volume    = {30},
	pages     = {4765--4774},
	year      = {2017}
}

@article{marrel2024,
	author  = {Marrel, A. and Iooss, B.},
	title   = {Probabilistic Surrogate Modeling by Gaussian Process: A Review on Recent Insights in Estimation and Validation},
	journal = {Reliability Engineering \& System Safety},
	volume  = {247},
	pages   = {110094},
	year    = {2024}
}

@article{Morris1991,
	author  = {Morris, M. D.},
	title   = {Factorial Sampling Plans for Preliminary Computational Experiments},
	journal = {Technometrics},
	volume  = {33},
	number  = {2},
	pages   = {161--174},
	year    = {1991}
}

@article{Noaccoa2019,
	author  = {Noacco, V. and Sarrazin, F. and Pianosi, F. and Wagener, T.},
	title   = {Matlab/R Workflows to Assess Critical Choices in Global Sensitivity Analysis Using the {SAFE} Toolbox},
	journal = {MethodsX},
	volume  = {6},
	pages   = {2258--2280},
	year    = {2019}
}

@article{pianosi2015pawn,
	author  = {Pianosi, Francesca and Wagener, Thorsten},
	title   = {A simple and efficient method for global sensitivity analysis based on cumulative distribution functions},
	journal = {Environmental Modelling \& Software},
	volume  = {67},
	pages   = {1--11},
	year    = {2015},
	doi     = {10.1016/j.envsoft.2015.01.004}
}

@inproceedings{ribeiro2016,
	author    = {Ribeiro, M. T. and Singh, S. and Guestrin, C.},
	title     = {{Why Should I Trust You?}: Explaining the Predictions of Any Classifier},
	booktitle = {Proceedings of the 22nd ACM SIGKDD International Conference on Knowledge Discovery and Data Mining},
	pages     = {1135--1144},
	year      = {2016}
}

@article{pianosi2015,
	author  = {Pianosi, F. and Sarrazin, F. and Wagener, T.},
	title   = {A {MATLAB} Toolbox for Global Sensitivity Analysis},
	journal = {Environmental Modelling \& Software},
	volume  = {70},
	pages   = {80--85},
	year    = {2015}
}

@article{pianosi2016,
	author  = {Pianosi, F. and Beven, K. and Freer, J. and Hall, J. W. and Rougier, J. and Stephenson, D. B. and Wagener, T.},
	title   = {Sensitivity Analysis of Environmental Models: A Systematic Review with Practical Workflow},
	journal = {Environmental Modelling \& Software},
	year    = {2016},
	volume  = {79},
	pages   = {214--232},
	doi     = {10.1016/j.envsoft.2016.02.008}
}

@article{plischke2013,
	author  = {Plischke, E. and Borgonovo, E. and Smith, C. L.},
	title   = {Global Sensitivity Measures from Given Data},
	journal = {European Journal of Operational Research},
	volume  = {226},
	number  = {3},
	pages   = {536--550},
	year    = {2013},
	doi     = {10.1016/j.ejor.2012.11.047}
}

@article{sacks1989,
	author  = {Sacks, J. and Welch, W. J. and Mitchell, T. J. and Wynn, H. P.},
	title   = {Design and Analysis of Computer Experiments},
	journal = {Statistical Science},
	volume  = {4},
	number  = {4},
	pages   = {409--423},
	year    = {1989}
}

@book{saltelli2008,
	author    = {Saltelli, A. and Ratto, M. and Andres, T. and Campolongo, F. and Cariboni, J. and Gatelli, D. and Saisana, M. and Tarantola, S.},
	title     = {Global Sensitivity Analysis: The Primer},
	publisher = {John Wiley \& Sons},
	address   = {Chichester, UK},
	year      = {2008}
}

@article{sobol2001,
	author  = {Sobol', I. M.},
	title   = {Global Sensitivity Indices for Nonlinear Mathematical Models and Their Monte Carlo Estimates},
	journal = {Mathematics and Computers in Simulation},
	volume  = {55},
	number  = {1--3},
	pages   = {271--280},
	year    = {2001}
}

@article{tarantola2024,
	author  = {Tarantola, S.},
	title   = {An Annotated Timeline of Sensitivity Analysis},
	journal = {Environmental Modelling \& Software},
	volume  = {174},
	pages   = {105977},
	year    = {2024}
}

@article{tian2024,
	author  = {Tian, W.},
	title   = {Towards Advanced Uncertainty and Sensitivity Analysis of Building Energy Performance Using Machine Learning Techniques},
	journal = {Journal of Building Performance Simulation},
	year    = {2024},
	doi     = {10.1080/19401493.2024.2387071}	
}

\end{document}